\documentclass[letterpaper]{article}
\usepackage{aaai2027}
\usepackage[hyphens]{url}
\usepackage{graphicx}
\usepackage{natbib}
\usepackage{caption}
\usepackage{algorithm}
\usepackage{algorithmic}
\usepackage{amsmath}
\usepackage{amssymb}
\usepackage{dsfont}
\usepackage[table]{xcolor}
\definecolor{firstplacecolor}{RGB}{255,200,140}
\colorlet{firstplacecolor}{firstplacecolor!120}
\colorlet{secondplacecolor}{firstplacecolor!40}
\newcommand{\topvalue}[1]{\cellcolor{firstplacecolor}#1}
\newcommand{\runnerupvalue}[1]{\cellcolor{secondplacecolor}#1}
\usepackage{newfloat}
\usepackage{listings}
\DeclareCaptionStyle{ruled}{labelfont=normalfont,labelsep=colon,strut=off}
\floatstyle{ruled}
\newfloat{listing}{tb}{lst}{}
\floatname{listing}{Listing}

\usepackage{booktabs}

\title{FloorSDF: Floorplan Reconstruction Through Field Prediction and Geometry-Aware Vectorization}

\author{
    Sanjay Acharjee\textsuperscript{\rm 1},
    Abir Khan Ratul\textsuperscript{\rm 1},
    Diego Patiño\textsuperscript{\rm 2}\corresponding,
    and Md Nazmus Sakib\textsuperscript{\rm 1}\corresponding
}

\affiliations{
    \textsuperscript{\rm 1}Department of Civil Engineering\\
    \textsuperscript{\rm 2}Department of Computer Science and Engineering\\
    University of Texas at Arlington, Arlington, TX, USA\\
    \{sanjay.acharjee, abirkhan.ratul, diego.patino, mdnazmus.sakib\}@uta.edu
}

\newcommand{\densitymap}{\mI}
\newcommand{\predictedSDF}{\hat{\mS}}
\newcommand{\predictornetwork}{f_{\boldsymbol{\phi}}}
\newcommand{\gtSDF}{\mS^{gt}}
\newcommand{\rasterizedpolygons}{\boldsymbol{\Omega}}
\newcommand{\truncatedgtSDF}{\bar{\mS}^{gt}}
\newcommand{\refinmentgnn}{g_{\boldsymbol{\psi}}}

\usepackage{amsmath,amsfonts,bm}

\def\1{\bm{1}}

\def\vv{{\mathbf{v}}}

\def\mI{{\mathbf{I}}}

\def\mP{{\mathbf{P}}}

\def\mS{{\mathbf{S}}}

\DeclareMathAlphabet{\mathsfit}{\encodingdefault}{\sfdefault}{m}{sl}
\SetMathAlphabet{\mathsfit}{bold}{\encodingdefault}{\sfdefault}{bx}{n}

\def\gR{{\mathcal{R}}}

\def\sR{{\mathbb{R}}}

\begin{document}

\maketitle

\begin{abstract}
Recent 3D scan-to-floorplan reconstruction methods typically employ structured decoders that jointly infer room instances, polygon topology, and corner geometry. This study examines whether such decoder complexity is necessary when the dense prediction target inherently reveals layout structure. We propose FloorSDF, a novel method that predicts a fixed-scale truncated signed distance field (SDF) from a top-down density map for floorplan reconstruction. The SDF's sign and magnitude provide cues for room support, boundary distance, and interior depth, enabling efficient deterministic field-to-vector operations to recover room instances and polygons. A $0.19$M-parameter graph neural network (GNN) subsequently corrects residual vertex errors. On the Structured3D dataset, the proposed method achieves the highest Angle F1 score among the compared approaches. On the SceneCAD validation split, it matches the highest Room IoU and achieves the best Corner and Angle F1 scores under the same evaluation protocol. These findings demonstrate that an informative field representation can replace much of the structural reasoning typically assigned to learned polygon decoders.
\end{abstract}

\begin{links}
    \link{Project \& Supp.}{https://iset-lab.github.io/FloorSDF}
\end{links}

\section{Introduction}

Reconstructing a two-dimensional floorplan from a three-dimensional point cloud is a fundamental problem in indoor scene understanding. RGB-D cameras, LiDARs, and mobile scanning platforms can capture detailed indoor geometry, but the resulting point clouds are large, irregular, and difficult to use directly. A floorplan, instead, provides a compact, editable representation that supports applications such as indoor mapping, navigation, robotics, scene understanding, and building information modeling~\cite{P01_liu2018floornet, P02_chen2019floorsp}. Recovering this representation is challenging because the output is not merely a collection of detections. Room boundaries must form closed polygons, neighboring rooms must remain spatially consistent, and corners and wall directions must be localized accurately despite clutter, occlusion, and incomplete observations.

Early approaches addressed these requirements through geometric processing, including projection, line detection, graph construction, and structured optimization~\cite{cabral2014piecewise, ikehata2015structured}. Learning-based methods later improved robustness by combining point, image, and top-view representations or by predicting intermediate room and boundary cues~\cite{P01_liu2018floornet, P02_chen2019floorsp}. More recent systems move a larger portion of the reconstruction process into learned structured decoders. HEAT~\cite{chen2022heat} predicts planar graph structure, RoomFormer~\cite{P04_yue2023roomformer} directly generates room polygons using hierarchical queries, and FRI-Net~\cite{P05_xu2024frinet} learns room-wise implicit representations. These methods achieve strong accuracy, but their decoders must jointly learn discrete layout structure and precise continuous geometry simultaneously from incomplete scan evidence.

This raises a basic design question. Must all of this structural reasoning be learned inside a polygon decoder? Our hypothesis is that much of the burden attributed to polygon decoding arises from the representation supplied to it, i.e., when the dense prediction exposes room support and boundary distance consistently, most polygon structure can be recovered without a learned structured decoder. Even recent methods often rely on geometric regularization, optimization, or post-processing to obtain consistent layouts~\cite{P02_chen2019floorsp,stekovic2021montefloor,su2023slibo}. This motivates exploring continuous geometric representations encoding layout structure before explicit polygon reconstruction.

We test this hypothesis using a fixed-scale truncated SDF as the interface between dense prediction and polygon reconstruction. Lightweight deterministic operations recover the layout structure from the field, while a small graph refiner corrects residual geometric errors. This design shifts the main learning burden from polygon generation to dense geometric prediction.

Experiments on Structured3D \cite{zheng2020structured3d} and SceneCAD \cite{avetisyan2020scenecad} show that combining continuous
field prediction with explicit geometric vectorization achieves strong room and corner reconstruction, and yields the best wall-angle performance among the compared methods. These results suggest that a carefully supervised continuous field, combined with explicit geometric reasoning, can serve as a competitive alternative to directly learning the complete polygon-generation process.

Our contributions are as follows:
\begin{itemize}

\item We introduce a fixed-scale truncated SDF target that preserves a consistent pixel-based distance across all scenes while encoding both room regions and boundary geometry.

\item We show that lightweight deterministic field-to-vector operations can recover room instances and polygon structure directly from the predicted SDF, requiring only a $0.19$M-parameter refiner for residual vertex correction.

\item With $41.1$M parameters, our method achieves the best Angle F1 on Structured3D and the best Corner and Angle F1 on SceneCAD while matching the highest Room IoU.

\end{itemize}

\section{Related Work}

\paragraph{Geometry-Based Floorplan Reconstruction.}

Early methods recover layout structure by projecting a three-dimensional scan onto the horizontal plane and detecting wall evidence using line extraction, geometric fitting, or voting schemes such as the Hough transform~\cite{illingworth1988hough, okorn2010toward, adan20113d}. Other methods formulate the problem as a structured optimization~\cite{cabral2014piecewise,ikehata2015structured} using graph-based reasoning to obtain consistent layouts from noisy observations. More recent geometry-driven pipelines regularize detected wall planes, partitioning scenes into polygonal cells, or combine RANSAC-based line extraction with topology restoration~\cite{fang2021floorplan, fischler1981random, gao2024floor}. These approaches explicitly enforce geometric consistency, but their performance depends strongly on the reliability of low-level detections and on assumptions about wall orientation, visibility, and scene structure.

\paragraph{Learned Cues and Structured Reconstruction.}
Learning-based methods improve robustness by predicting room, wall, or corner evidence before applying a reconstruction procedure. FloorNet~\cite{P01_liu2018floornet} fuses point-cloud, top-view density, and image features to predict floorplans, demonstrating the value of combining three-dimensional and rasterized observations. Floor-SP~\cite{P02_chen2019floorsp} begins with learned room-instance predictions and recovers closed room loops through coordinate descent and repeated shortest-path optimization. Similarly, MonteFloor~\cite{stekovic2021montefloor} combines learned room proposals with structured search, using Monte Carlo Tree Search and differentiable rendering to select and refine polygonal layouts. ArrangementNet~\cite{huang2023arrangementnet} learns scene arrangements with a GNN, whereas our method combines fixed-scale SDF prediction, geometric polygonization, and residual vertex refinement.

\paragraph{Learned Graph and Polygon Prediction.}
More recent methods move structured reconstruction into learnable graph or polygon decoders. HEAT~\cite{chen2022heat} formulates floorplan recovery as planar graph reconstruction by detecting corners and reasoning over candidate edges with a Transformer~\cite{vaswani2017attention}. RoomFormer~\cite{P04_yue2023roomformer} predicts room polygons directly using hierarchical queries that represent rooms and their corner sequences. PolyRoom~\cite{polyroom_cite}, PolyGraph~\cite{polygraph_cite}, and CAGE~\cite{cage_cite} further develop learned polygon and graph representations to improve room decomposition, topology, and boundary accuracy. These approaches reduce reliance on handcrafted reconstruction procedures, but their decoders must jointly infer room instances, polygon connectivity, vertex ordering, and precise corner geometry from incomplete observations.

\paragraph{Implicit and Geometry-Aware Representations.}
Complementary work studies how layout geometry should be represented inside the model. FRI-Net~\cite{P05_xu2024frinet} introduces room-wise implicit representations to model room shape more globally than corner- or box-based formulations. SLIBO-Net~\cite{su2023slibo} uses a slicing-box representation with local geometric regularization to improve structural plausibility and boundary detail. PolyDiffuse~\cite{chen2023polydiffuse} treats polygon reconstruction as conditional generation with guided set diffusion, illustrating how generative priors can regularize polygonal outputs.

Representation choice can be as important as decoder capacity. Unlike binary occupancy masks or sparse boundary and corner heatmaps, an SDF
provides region membership through its sign and boundary distance through its magnitude, while its gradients offer local orientation
cues~\cite{park2019deepsdf}. We investigate whether this information is sufficient to replace much of the learned polygon-decoding process with
lightweight deterministic geometry.

\section{Method}

\begin{figure*}
    \centering
    \includegraphics[width=1\linewidth]{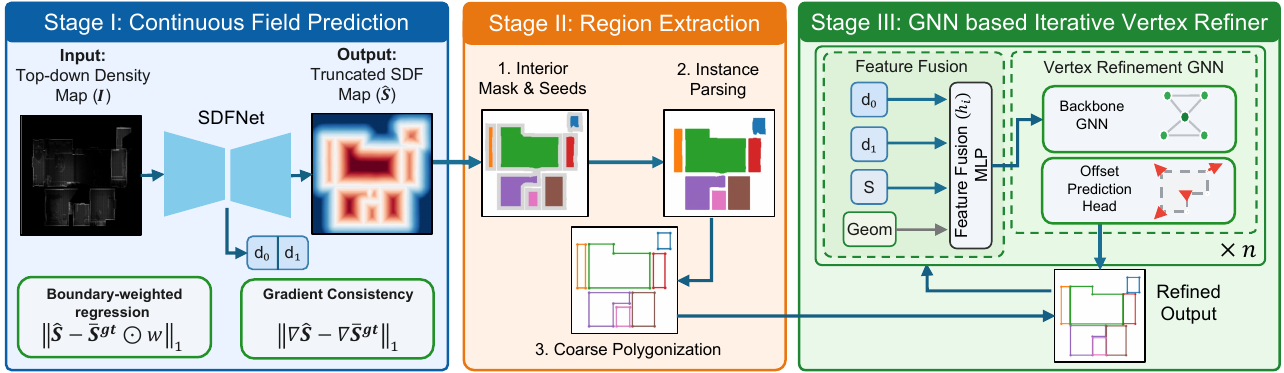}
    \caption{Overview of the Proposed Framework.
    Stage~I predicts a truncated SDF from a top-down density map. Stage~II converts the field into initial room polygons using lightweight region extraction and polygonization. Stage~III iteratively refines polygon vertices using decoder, field, and local geometric features.}
    \label{fig:method_overview}
\end{figure*}

Given a top-down density map, we design a network to predict a fixed-scale truncated SDF. Then, deterministic field-to-vector operations recover initial room polygons, and finally, a lightweight GNN corrects residual vertex errors (Figure~\ref{fig:method_overview}). Unlike structured polygon decoders, the learned refiner does not infer room instances, connectivity, or vertex ordering from scratch. This choice deliberately places the learning burden on field prediction. We call our method FloorSDF.

\subsection{Problem Formulation}

Given a 3D point cloud $\mP \in \sR^{m \times 3}$ from a scanned indoor environment, we project its points onto the horizontal plane to obtain a top-down density map $\densitymap \in [0,1]^{H \times W}$ following the input representation from previous works~\cite{P05_xu2024frinet,P04_yue2023roomformer,cage_cite}. We aim to predict the room layout capturing the scene's floorplan, represented as
\begin{equation}
\hat{\gR}=\{\hat{R}_k\}_{k=1}^{\hat{K}},\;\hat{R}_k=\left(\hat{\mathbf{v}}_{k,1},
\ldots,\hat{\mathbf{v}}_{k,\hat{n}_k}\right),\;\hat{\mathbf{v}}_{k,i}\in\mathbb{R}^{2},
\end{equation}
with $\hat{K}$ the number of predicted rooms, $\hat{n}_k$ the
number of vertices in the $k$-th predicted room, and $\hat{R}_k$ an
ordered sequence of vertices defining a closed polygon. The reconstruction $\hat{\gR}$ should provide a geometrically valid scene representation. Each room is represented by a polygon ring whose vertices correspond to wall corners and whose vertices define wall segments. The reconstruction should preserve the room-instance structure while accurately localizing corners and aligning polygon edges with the wall evidence in $\densitymap$.

\subsection{Stage I: Continuous Field Prediction}

Our approach's first stage is to predict a signed distance field (SDF) using an auto-encoder SDF network (SDFNet) denoted by $\predictornetwork$, parametrized by $\boldsymbol{\phi}$, and conditioned on an input density map such that
\begin{equation}
\predictedSDF=\predictornetwork(\densitymap)\in[-1,1]^{H\times W}.
\end{equation}
Negative values in $\predictedSDF$ indicate locations inside the rasterized union of room interiors, positive values indicate background locations, and the sign transition approximates the boundary between them. The SDFNet prediction network $\predictornetwork$ uses a ResNet-50 encoder \cite{he2016deep_resnet} and a U-Net-style decoder \cite{ronneberger2015u_unet} with skip connections between corresponding resolutions. We use the intermediate decoder's layers to extract input features to inform vertex refinement in Stage~III, described in Section~\ref{subsec:stage_III}.
\paragraph{Fixed-scale SDF Target.}

Let $\rasterizedpolygons_i$ be the rasterized interior of annotated room $i$, obtained by independently rounding and filling its polygon. We define its pixel-wise SDF as
\begin{equation}
\label{eq:signed_distance}
\gtSDF_i(\mathbf{x}) =
\begin{cases}
-\operatorname{dist}(\mathbf{x},\rasterizedpolygons_i^{c}),
& \mathbf{x}\in\rasterizedpolygons_i,\\
\operatorname{dist}(\mathbf{x},\rasterizedpolygons_i),
& \mathbf{x}\notin\rasterizedpolygons_i.
\end{cases}
\end{equation}
Here, $\rasterizedpolygons_i^{c}$ denotes the complement of room mask $\rasterizedpolygons_i$ on the image grid. We combine the room fields by pointwise minimum, $\gtSDF(\mathbf{x})=\min_i\gtSDF_i(\mathbf{x})$. This retains room-wise depth cues that can be lost when distances are computed from a union mask. Instead of directly supervising $\predictornetwork$ with $\gtSDF$, we use a fixed-scale truncated target SDF defined as
\begin{equation}
\label{eq:truncated_sdf}
\truncatedgtSDF(\mathbf{x})=\textsc{clip}\left(\frac{\gtSDF(\mathbf{x})}{\tau},-1,1\right),
\end{equation}

where $\tau$ is a fixed truncation distance that remains constant across all scenes. Using a truncated SDF limits the regression range away from boundaries. Values at $\pm1$ indicate that $|\gtSDF(\mathbf{x})|\geq\tau$, allowing the model to concentrate its predictive capacity on regions most relevant to polygon extraction. Using the same $\tau$ on all scenes preserves a consistent distance scale across the dataset, unlike per-image normalization. Note that within the truncation range, multiplying $|\truncatedgtSDF(\mathbf{x})|$ by $\tau$ recovers $|\gtSDF(\mathbf{x})|$ in pixels. We examine the effect of distance scaling in Table~\ref{tab:ablation_representation}.

\paragraph{Training Objective.}
For each training sample, we optimize SDFNet using a boundary-weighted
regression loss and a first-order gradient-matching loss. The boundary loss encourages accurate SDF regression while assigning greater importance to pixels near room boundaries. We define it as
\begin{equation}
\label{eq:boundary_loss}
\mathcal{L}_{\mathrm{boundary}}=\frac{1}{HW}\sum_{\mathbf{x}}
w(\mathbf{x})\left|\predictedSDF(\mathbf{x})-\truncatedgtSDF(\mathbf{x})\right|
\end{equation}
with
\begin{equation}
\label{eq:sdf_weight}
w(\mathbf{x})=1+\beta\exp\left(-\frac{\gtSDF(\mathbf{x})^2}{2\sigma^2}\right),
\end{equation}
where $\beta$ controls the strength of the boundary emphasis and $\sigma$ controls the spatial extent over which this emphasis decays away from the boundary.

The gradient-matching loss preserves the local spatial variation and boundary orientation of the ground-truth SDF. We define it as
\begin{equation}
\label{eq:gradient_loss}
\mathcal{L}_{\mathrm{grad}}=\frac{\lVert \Delta_x\predictedSDF -\Delta_x \truncatedgtSDF \rVert _1}{H(W-1)}+\frac{ \lVert \Delta_y \predictedSDF - \Delta_y\truncatedgtSDF \rVert _1}{(H-1)W},
\end{equation}
where
$\Delta_x \mS_{i,j}=\mS_{i,j+1}-\mS_{i,j}$ and $\Delta_y \mS_{i,j}=\mS_{i+1,j}-\mS_{i,j}$ denote horizontal and vertical
forward finite difference approximations of the gradient, respectively. The total loss is a weighted sum of both losses, averaged over the training batch, such that
\begin{equation}
\label{eq:sdf_loss}
\mathcal{L}_{\mathrm{SDF}}=\mathcal{L}_{\mathrm{boundary}}+\lambda_g \mathcal{L}_{\mathrm{grad}},
\end{equation}
where $\lambda_g$ controls the contribution of the $\mathcal{L}_{\mathrm{grad}}$ term. At inference, we optionally average inverse-aligned SDF predictions over four rotations and their reflections ($D_4$)~\cite{lim2017enhanced} before vectorization.

\subsection{Stage II: Region Extraction}
Stage~II converts the predicted SDF into room polygons using explicit field-to-vector operations without a learned polygon decoder. The field sign defines room support, its magnitude provides interior-depth cues, and contour tracing recovers polygon connectivity before boundary regularization.
Let $\predictedSDF$ denote the field produced in Stage~I. We obtain the predicted interior mask and interior distance map as
\begin{equation}
\mathbf{M}(\mathbf{x}) = \mathds{1} \left[\predictedSDF(\mathbf{x})<0 \right],\qquad \mathbf{D} = \mathbf{M}\odot[-\predictedSDF]_{+},
\end{equation}
where $\mathds{1}[\cdot]$ denotes the indicator function, $\odot$ denotes element-wise multiplication, and $[z]_{+}=\max(z,0)$ is applied element-wise. Consequently, larger values of $\mathbf{D}$ identify locations farther from predicted room boundaries.

For layouts requiring instance separation, we extract deep-interior seed regions using
\begin{align}
t_{\mathrm{seed}} &= \max\left(\alpha\|\mathbf{D}\|_{\infty},\delta\right) \text{ and} \\
\mathbf{F}(\mathbf{x})&=\mathds{1}\left[\mathbf{D}(\mathbf{x})>t_{\mathrm{seed}}\right],
\end{align}
where $\alpha,\delta\in[0,1]$ controls the relative and minimum seed depth, respectively and
$\|\mathbf{D}\|_{\infty}=\max_{\mathbf{x}}\mathbf{D}(\mathbf{x})$.
The connected components of $\mathbf{F}$ form reliable interior markers:
\begin{equation}
\{C_k\}_{k=1}^{K_{\mathrm{seed}}}=\textsc{CC}(\mathbf{F}),
\end{equation}
where $\textsc{CC}$ denotes connected-component extraction, $C_k$ is the set of pixels in the $k$-th seed component, and $K_{\mathrm{seed}}$ is the number of detected seed components. We apply marker-based watershed to the cleaned binary room mask using the SDF-derived markers. When instance separation is unnecessary, we retain the largest connected component of $\mathbf{M}$ directly. We vectorize each recovered region by tracing its contour. Then, we use Douglas--Peucker simplification~\cite{douglas1973algorithms} to produce an orientation-neutral candidate that preserves arbitrary wall directions. From the same contour, we construct a rectilinear candidate using an estimated orthogonal frame.

Let $s$ denote the fraction of contour-edge length whose orientation agrees with either axis of this frame within an angular tolerance $\theta$. The geometry gate selects the rectilinear candidate when
$s\geq\eta_s$ and its rasterized IoU with the recovered region exceeds $\eta_R$; otherwise, it retains the orientation-neutral candidate. We provide details of the orthogonal-frame estimation, candidate construction,
cleanup, and the selected thresholds in the supplementary material.

\subsection{Stage III: GNN-based Iterative Vertex Refinement}\label{subsec:stage_III}

Stage~II already determines the room instances, polygon connectivity, and vertex ordering. Hence, the refiner performs only residual
geometric correction, i.e., it adjusts vertices affected by rasterization and contour simplification while preserving the recovered structure.
For each vertex $\mathbf{v}_i$, we construct a field-conditioned
descriptor
\begin{equation}
\label{eq:vertex_descriptor}
\mathbf{x}_i=\textsc{Cat}\left(\mathbf{d}_0(\mathbf{v}_i),\mathbf{d}_1(\mathbf{v}_i),\hat{\mathbf{S}}(\mathbf{v}_i),\nabla\hat{\mathbf{S}}(\mathbf{v}_i),\lvert \nabla^2\hat{\mathbf{S}}(\mathbf{v}_i)\rvert,\mathbf{g}_i\right)
\end{equation}
where $\textsc{Cat}(\cdot)$ denotes feature concatenation and $\lvert\nabla^2\hat{\mathbf{S}}\rvert$ is the absolute value of the predicted field's discrete Laplacian. Here, $\mathbf{d}_0$ and $\mathbf{d}_1$ are multi-scale decoder feature maps from the SDFNet, while $\mathbf{g}_i$ contains edge directions, normalized lengths, and the interior angle for vertex $i$. The descriptor therefore combines learned boundary evidence from SDFNet with the current local polygon geometry. We apply the refiner iteratively.

Let us denote the ordered polygon vertices at refinement iteration $r$ by
\begin{equation}
\mathbf{V}^{(r)}=\left[\mathbf{v}^{(r)}_1,\ldots,\mathbf{v}^{(r)}_N\right]^\top\in \mathbb{R}^{N\times 2},
\end{equation}
where $\mathbf{V}^{(0)}$ is the initial polygon obtained from Stage~II and $N$ is the number of polygon vertices. At each iteration, we recompute the descriptor in Equation~\eqref{eq:vertex_descriptor} at the current vertex position, yielding
$\mathbf{x}_i^{(r)}$. An embedding MLP initializes the vertex states. Circular message passing then allows each vertex to aggregate information from its two adjacent vertices following
\begin{equation}
\label{eq:iterative_refinement}
\begin{aligned}
\mathbf{h}_i^{(r,0)}&=\textsc{MLP}_{\mathrm{emb}}\left(\mathbf{x}_i^{(r)}\right),\\\mathbf{h}_i^{(r,t+1)}&=\mathbf{h}_i^{(r,t)}+\refinmentgnn^t\!\left(\left[\mathbf{h}_i^{(r,t)},\mathbf{h}_{i-1}^{(r,t)},\mathbf{h}_{i+1}^{(r,t)}\right]\right),\\\Delta\mathbf{v}_i^{(r)}&=m\,\tanh\!\left(\textsc{Head}\left(\mathbf{h}_i^{(r,T)}\right)\right),\\\mathbf{v}_i^{(r+1)}&=\mathbf{v}_i^{(r)}+\Delta\mathbf{v}_i^{(r)}.
\end{aligned}
\end{equation}
Here, $\mathbf{h}_i^{(r,t)}$ denotes the hidden state of vertex $i$ after message-passing layer $t$ at refinement iteration $r$, $\refinmentgnn^t$ is a learnable message-update function, and $T$ is the number of message-passing layers. Circular indexing connects the first and last vertices of the polygon. The parameter $m$ bounds the displacement of each coordinate through the $\tanh$ activation. Here $\operatorname{Head}$ is a two-layer offset-prediction MLP that maps the final vertex state to a two-dimensional displacement and $\Delta \vv$ is the predicted offset.

At each refinement iteration, field features are re-sampled at the updated vertex locations, and geometric descriptors are recomputed from the current polygon. We reuse the same message-passing network across iterations, and apply all the vertex offsets simultaneously. Bounded offsets stabilize refinement, while zero-initializing the final linear layer causes the network to preserve the input polygon initially.

\paragraph{Training Objective.}
In Stage~III, the SDFNet is frozen. We train the refiner on the coarse polygons produced by Stage~II. To supervise the refiner, we match predicted and ground-truth rooms by region overlap. Matched vertices receive full supervision toward their assigned corners, whereas unmatched vertices receive reduced supervision toward their closest projections on the ground-truth boundary. Let $\mathbf{t}_i^{(r)}$ be the bounded target displacement and $a_i^{(r)}$ its supervision weight computed during target construction. We optimize
\begin{equation}
\label{eq:ref_loss}
\mathcal{L}_{\mathrm{ref}} = \frac{1}{R_{\mathrm{train}}} \sum_{r=0}^{R_{\mathrm{train}}-1} \frac{1}{2N} \sum_{i=1}^{N} a_i^{(r)} \left\| \Delta\mathbf{v}_i^{(r)} - \mathbf{t}_i^{(r)} \right\|_1 .
\end{equation}
where $R_{\mathrm{train}}$ is the number of training refinement iterations. We recompute the targets after each update. We average the loss over all polygons in the batch. We provide further architectural and supervision details in the supplementary material.

\section{Experiments}

\begin{table*}%
\renewcommand{\arraystretch}{1.0}
\centering
\small
\setlength{\tabcolsep}{2.5pt}
\begin{tabular*}{\linewidth}{@{\extracolsep{\fill}}l ccc ccc ccc ccc}
\toprule
\textbf{Method} & \textbf{Params} & \textbf{Train} & \textbf{Infer.}
& \multicolumn{3}{c}{\textbf{Room}}
& \multicolumn{3}{c}{\textbf{Corner}}
& \multicolumn{3}{c}{\textbf{Angle}} \\
\cmidrule(lr){5-7} \cmidrule(lr){8-10} \cmidrule(lr){11-13}
& \textbf{(M)} & \textbf{(h)} $\downarrow$ & \textbf{(ms)} $\downarrow$
& \textbf{P} & \textbf{R} & \textbf{F1}
& \textbf{P} & \textbf{R} & \textbf{F1}
& \textbf{P} & \textbf{R} & \textbf{F1} \\
\midrule
HEAT~\cite{chen2022heat}
& 48.9 & \runnerupvalue{3.70} & 73.19
& 96.9 & 94.0 & 95.4
& 81.7 & 83.2 & 82.5
& 77.6 & 79.0 & 78.3 \\
RoomFormer~\cite{P04_yue2023roomformer}
& \topvalue{40.6} & 4.84 & \topvalue{15.61}
& 97.9 & 96.7 & 97.3
& 89.2 & 85.3 & 87.2
& 83.0 & 79.6 & 81.3 \\
SLIBO-Net~\cite{su2023slibo}
& -- & -- & --
& 99.1 & 97.8 & 98.4
& 88.9 & 82.1 & 85.4
& 87.8 & 81.2 & 84.4 \\
PolyRoom~\cite{polyroom_cite}
& 42.2 & 24.67 & 56.57
& 98.9 & 97.7 & 98.3
& \runnerupvalue{94.6} & 86.1 & 90.2
& 89.3 & 81.4 & 85.2 \\
FRI-Net~\cite{P05_xu2024frinet}
& 58.6 & 15.85 & 306.09
& \runnerupvalue{99.5} & \topvalue{98.7} & \topvalue{99.1}
& 90.8 & 84.9 & 87.8
& 89.6 & 84.3 & 86.9 \\
PolyGraph~\cite{polygraph_cite}
& -- & -- & --
& 95.7 & 97.9 & 96.7
& 92.4 & 82.2 & 88.3
& 89.2 & 79.4 & 85.4 \\
CAGE~\cite{cage_cite}
& 211.3 & 17.17 & \runnerupvalue{25.70}
& \topvalue{99.6} & \topvalue{98.7} & \topvalue{99.1}
& \topvalue{95.0} & \topvalue{88.6} & \topvalue{91.7}
& \runnerupvalue{92.5} & \runnerupvalue{86.4} & \runnerupvalue{89.3} \\
\midrule
\textbf{FloorSDF (Ours)}
& \runnerupvalue{41.1} & \topvalue{0.79} & 79.49 (28.87)
& 99.2 & \runnerupvalue{98.0} & \runnerupvalue{98.6}
& 94.3 & \runnerupvalue{87.9} & \runnerupvalue{91.0}
& \topvalue{93.4} & \topvalue{87.2} & \topvalue{90.2} \\
\bottomrule
\end{tabular*}
\normalsize
\caption{Structured3D test-set comparison.
P/R denote precision/recall. We estimate training time and measure per-scene latency (batch size 1) on one H200. FloorSDF uses $D_4$ for the reported scores. Parentheses show latency without $D_4$. Dark/light shading marks best/second-best values. Dashes indicate unavailable values.}
\label{tab:structured3d_results}
\end{table*}

\subsection{Experimental Setup}

\paragraph{Datasets.}
We evaluate on Structured3D~\cite{zheng2020structured3d}, a large-scale synthetic indoor dataset with diverse layouts, each with a $256\times256$ top-down density map annotated with ground-truth room polygons excluding doors and windows. We use the predefined split and processing protocols adopted in~\cite{stekovic2021montefloor,P04_yue2023roomformer,P05_xu2024frinet}, with $3{,}000$, $250$, and $250$ samples for training, validation, and testing, respectively. Additionally, we evaluate on SceneCAD~\cite{avetisyan2020scenecad}, which provides room-layout annotations from real-world RGB-D scans, $828$ for training and $127$ for validation~\cite{P04_yue2023roomformer,P05_xu2024frinet,cage_cite}. Each scan in SceneCAD has only a single annotated room polygon that may include non-Manhattan walls. We therefore retain the largest connected component of the SDF sign mask instead of applying multi-room watershed separation. No sample-specific ground-truth room count is used. We provide additional preprocessing, rasterization, split, and evaluation protocol details in the supplementary material.

\paragraph{Baselines.}

On Structured3D, we compare with representative graph-based, polygon-prediction, and implicit-representation approaches, including HEAT~\cite{chen2022heat}, RoomFormer~\cite{P04_yue2023roomformer}, SLIBO-Net~\cite{su2023slibo}, PolyRoom~\cite{polyroom_cite}, FRI-Net~\cite{P05_xu2024frinet}, PolyGraph~\cite{polygraph_cite}, and CAGE~\cite{cage_cite}. Baseline results and parameter counts follow CAGE~\cite{cage_cite}. We benchmark computational costs using the available implementations. For SceneCAD, we compare against Floor-SP~\cite{P02_chen2019floorsp}, HEAT~\cite{chen2022heat}, RoomFormer~\cite{P04_yue2023roomformer}, FRI-Net~\cite{P05_xu2024frinet}, PolyRoom~\cite{polyroom_cite}, and CAGE~\cite{cage_cite}. SceneCAD baseline results also follow CAGE~\cite{cage_cite}.

\paragraph{Evaluation Metrics.}
We report room, corner, and angle precision, recall, and F1 following MonteFloor and RoomFormer. We match rooms if their mask IoU is greater than a threshold, i.e., $>0.5$, and compute corner and angle metrics only for matched room pairs using $10$-pixel and $5^\circ$ thresholds on Structured3D. For SceneCAD, which contains one annotated room per sample, we follow CAGE by reporting Room IoU and using $20$-pixel and $5^\circ$ thresholds for corner and angle evaluation, respectively.

\paragraph{Implementation Details.}
SDFNet uses an ImageNet-pretrained ResNet-50 encoder and a U-Net-style decoder with a single-channel $\tanh$ head. The predictor contains $40.9$M parameters. The $0.19$M-parameter vertex refiner uses the $107$-dimensional descriptor in Equation~\eqref{eq:vertex_descriptor}, a dimension of $128$, three circular message-passing layers, and a two-layer offset head, and $41.1$M parameters for the system.

We train SDFNet and the refiner separately using AdamW~\cite{loshchilov2019decoupled}  with batch size $8$. For SDF training, we set $\tau=32$, $\lambda_g=0.2$, $\beta=5$, $\sigma=3$, an initial learning rate of $3\times10^{-4}$, and weight decay of $10^{-4}$. We train the SDFNet for $200$ epochs on Structured3D and $110$ epochs on SceneCAD. After freezing SDFNet, we train the corresponding refiners for $40$ and $20$ epochs with $R_{\mathrm{train}}=3$ unrolled steps. We use a total of $R=2$ refinement steps. On Structured3D, we average the eight $D_4$ field predictions (four rotations and their reflections) after aligning each to the original image, on SceneCAD, $D_4$ averaging is disabled. We explored and selected all configurations on the validation set, and fixed them for evaluation. Further implementation details are provided in the supplementary material.

\subsection{Reconstruction on the Structured3D Dataset}

\begin{figure}%
    \centering
    \includegraphics[width=1.0\linewidth, height=0.45\textheight, keepaspectratio]{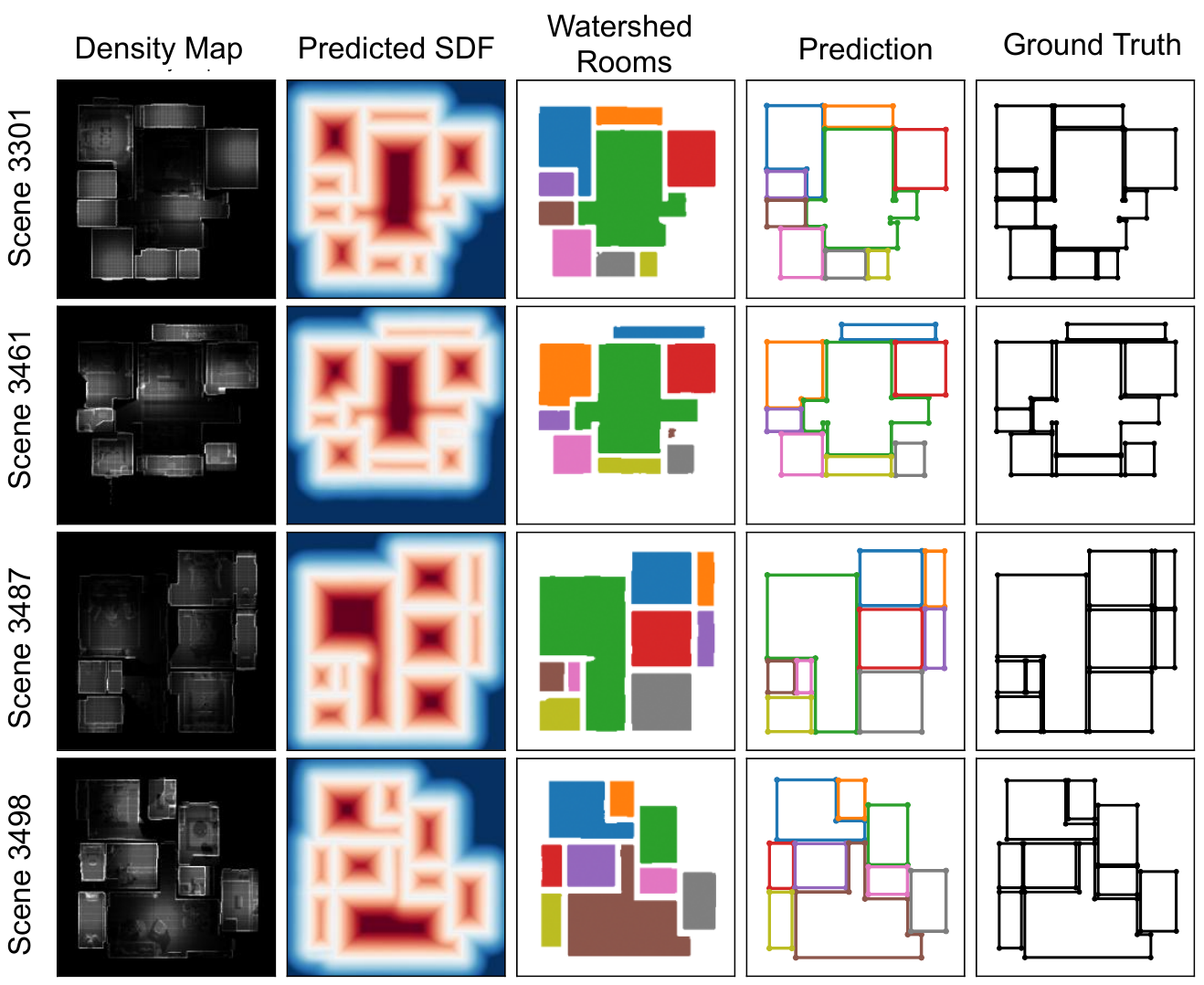}
    \caption{Proposed Pipeline. The SDFNet predicts a distance field $\predictedSDF$ conditioned on $\densitymap$, from which the watershed separates room instances. Polygonization and vertex refinement then convert the regions into structured room polygons.}
   \label{fig:qualitative_pipeline}
\end{figure}

\begin{figure}[t]
    \centering
    \includegraphics[
        width=\linewidth,
        keepaspectratio
    ]{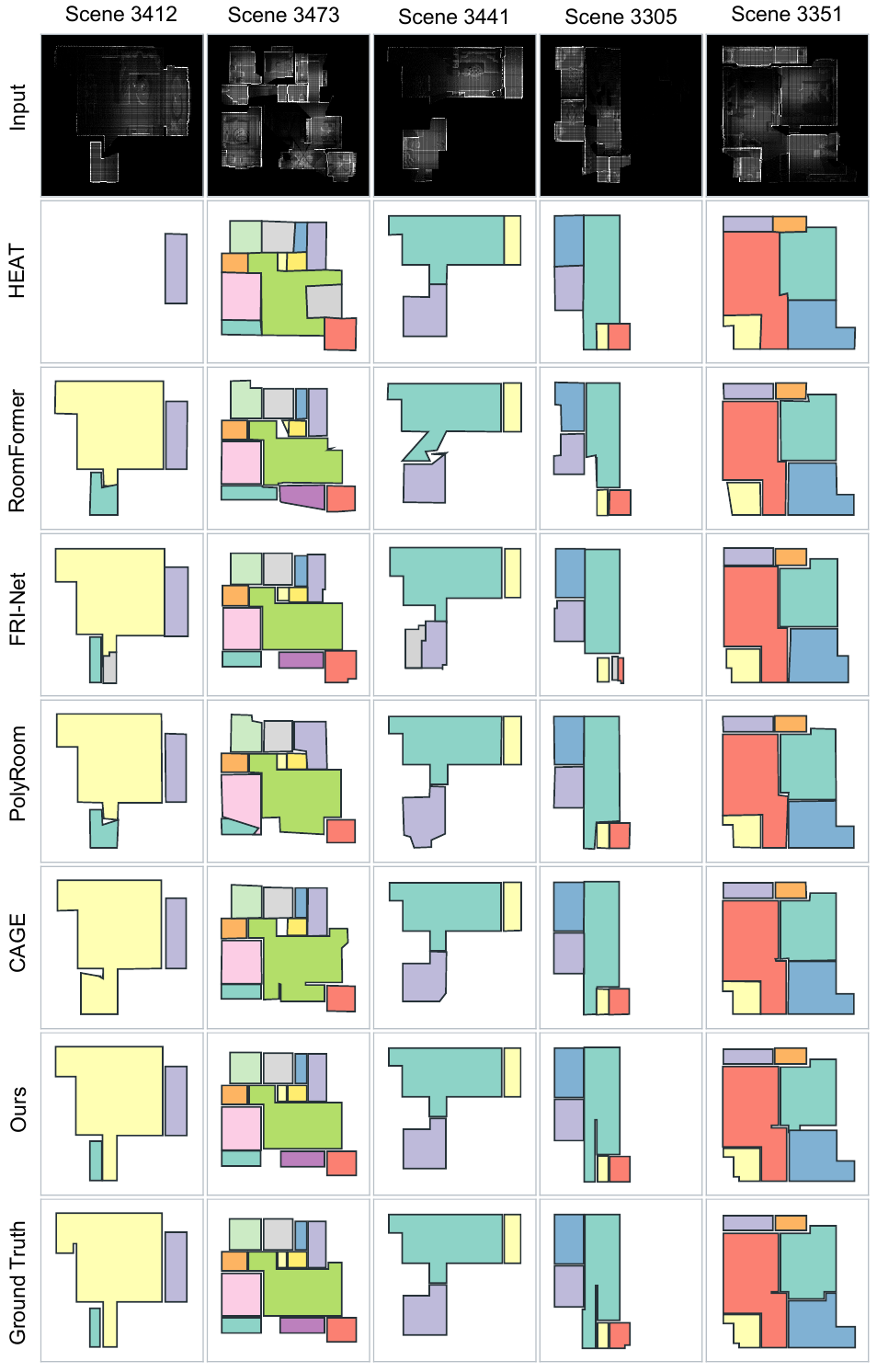}
    \caption{Comparative Results on Challenging Structured3D Scenes. Colors denote room instances. Our method preserves closed boundaries, shared walls, and aligned corners. Failures mainly result from missing evidence near walls and occluded corners.}
    \label{fig:qualitative_comparison}
\end{figure}

Table~\ref{tab:structured3d_results} compares our method with floorplan-reconstruction approaches on the Structured3D test split. We select the configuration, including the SDF predictor, vertex refiner, polygonization strategy, and $D_4$ field averaging, exclusively on the validation split and evaluate it on the test split without modification. Figure~\ref{fig:qualitative_pipeline} shows intermediate outputs, and Figure~\ref{fig:qualitative_comparison} compares against competing methods. Note how our pipeline converts a dense field into structured, geometrically consistent layouts that accurately capture room boundaries, corner locations, and complex multi-room configurations.
Our method achieves $98.6$ Room F1, $91.0$ Corner F1, and $90.2$ Angle F1. It achieves the highest angle precision and F1, exceeding CAGE by $0.9$ points in Angle F1. Its Room F1 is below CAGE and FRI-Net, both at $99.1$, while its Corner F1 is below CAGE at $91.7$. FloorSDF uses $41.1$M parameters, comparable to RoomFormer and approximately one-fifth of CAGE's, while achieving the lowest estimated training cost among benchmarked methods ($0.79$~h).

These results demonstrate the joint value of fixed-scale SDF prediction and explicit geometric reconstruction. Once the layout is encoded by an informative, consistently scaled SDF, lightweight deterministic geometry can recover room decomposition and polygon structure, while the small vertex refiner provides only local corrections. The fixed-grid field also enables correspondence-free $D_4$ averaging before vectorization, reducing orientation-dependent variation without matching room instances or polygon vertices across predictions. Inference takes $28.87$~ms per scene without $D_4$ averaging and $79.49$~ms with it. We provide an extended discussion of our results along with additional Structured3D reconstructions and representative failure cases in the supplementary material.

\subsection{Reconstruction on the SceneCAD Dataset}

Table~\ref{tab:scenecad_results} reports results on the SceneCAD validation split, as no public test set is available. We use the same SDFNet and refiner architectures and geometry-gated polygonization procedure, replacing watershed with largest-component selection for the single-room annotations.

Our method matches the best Room IoU at $93.7$ with CAGE~\cite{cage_cite}, and achieves the highest Corner Recall and F1 at $88.0$ and $91.6$. It achieves the highest Angle Precision and F1 at $82.4$ and $79.8$, while tying CAGE in Angle Recall at $77.3$. Compared with CAGE, it improves Corner and Angle F1 by $1.0$ and $0.6$ points, respectively. However, the PolyRoom method retains the highest Corner Precision.

SceneCAD complements Structured3D by evaluating the same continuous-field and geometry-gated vectorization on single-room, non-Manhattan layouts. The geometry gate retains oblique boundaries when rectification is not sufficiently supported. We provide additional SceneCAD comparisons and representative failure cases in the supplementary material.

\begin{table}
\centering
\small
\setlength{\tabcolsep}{1.1pt}
\renewcommand{\arraystretch}{1.0}
\begin{tabular}{p{90pt} c ccc ccc}
\toprule
 & \textbf{Room} & \multicolumn{3}{c}{\textbf{Corner}} & \multicolumn{3}{c}{\textbf{Angle}} \\
\cmidrule(lr){2-2} \cmidrule(lr){3-5} \cmidrule(lr){6-8}
\textbf{Method} & \textbf{IoU} & \textbf{P} & \textbf{R} & \textbf{F1} & \textbf{P} & \textbf{R} & \textbf{F1} \\
\midrule
Floor-SP~\cite{P02_chen2019floorsp} & 91.6 & 89.4 & 85.8 & 87.6 & 74.3 & 71.9 & 73.1 \\
HEAT~\cite{chen2022heat} & 84.9 & 87.8 & 79.1 & 83.2 & 73.2 & 67.8 & 70.4 \\
RoomFormer~\cite{P04_yue2023roomformer} & 91.7 & 92.5 & 85.3 & 88.8 & 78.0 & 73.7 & 75.8 \\
FRI-Net~\cite{P05_xu2024frinet} & 92.3 & 92.8 & 85.9 & 89.2 & 78.3 & 73.6 & 75.9 \\
PolyRoom~\cite{polyroom_cite} & \runnerupvalue{92.8} & \topvalue{96.8} & 86.1 & \runnerupvalue{91.2} & \runnerupvalue{81.7} & \runnerupvalue{74.5} & 78.0 \\
CAGE~\cite{cage_cite} & \topvalue{93.7} & 93.7 & \runnerupvalue{87.7} & 90.6 & 81.2 & \topvalue{77.3} & \runnerupvalue{79.2} \\
\midrule
\textbf{FloorSDF (Ours)} & \topvalue{93.7} & \runnerupvalue{95.4} & \topvalue{88.0} & \topvalue{91.6} & \topvalue{82.4} & \topvalue{77.3} & \topvalue{79.8} \\
\bottomrule
\end{tabular}%
\normalsize
\caption{SceneCAD validation results. Baseline scores are from CAGE~\cite{cage_cite}.}
\label{tab:scenecad_results}
\end{table}

\subsection{Ablation Study}
\label{sec:ablation}

Both SDF variants in Table~\ref{tab:ablation_representation} use per-room distances. Tables~\ref{tab:ablation_polygonizer}--%
\ref{tab:ablation_stack} use the final per-room SDF predictor. A dagger ($^\dagger$) marks the setting used in the full model.

\paragraph{Dense Representation.}
Table~\ref{tab:ablation_representation} compares binary occupancy followed by a Euclidean distance transform (EDT), per-image-normalized SDF, and our fixed-scale truncated SDF using the same architecture and geometry pipeline. The fixed-scale SDF improves over occupancy+EDT by $3.75$, $6.14$, and $6.48$ points in Room, Corner, and Angle F1 and outperforms per-image normalization. This shows that directly predicting a consistently scaled distance field provides more reliable instance separation and boundary geometry than recovering distance from a thresholded occupancy mask. Per-image normalization underperforms because the same field value represents different pixel distances across scenes.

\begin{table}%
\centering
\small
\setlength{\tabcolsep}{1.25pt}
\begin{tabular}{lccc}
\toprule
\textbf{Dense Representation}
& \textbf{Room F1}
& \textbf{Corner F1}
& \textbf{Angle F1} \\
\midrule
Binary occupancy + EDT & 94.07 & 84.28 & 83.03 \\
Per-image-normalized SDF & 91.23 & 81.96 & 80.91 \\
\textbf{Fixed-scale truncated SDF $^\dagger$}
& \topvalue{97.81} & \topvalue{90.41} & \topvalue{89.51} \\
\bottomrule
\end{tabular}
\normalsize
\caption{Dense-representation Ablation on the Structured3D Validation
Split. All variants use the same architecture, training schedule,
region extraction, and geometry-gated polygonization. Vertex refinement
and $D_4$ averaging are disabled.}
\label{tab:ablation_representation}
\end{table}

\paragraph{Polygonization Strategy.}
The polygonizer controls boundary regularization after room extraction. Table~\ref{tab:ablation_polygonizer} compares the orientation-neutral generic baseline with our geometry-gated approach. Although the generic contour preserves unrestricted wall directions, raster-induced edge deviations reduce its angular accuracy. The geometry-gated polygonization method applies rectification only when supported by the recovered shape, improving Room, Corner, and Angle F1 by $0.11$, $0.48$, and $8.83$ points, respectively. We therefore use it in the final configuration.

\begin{table}%
\centering
\small
\setlength{\tabcolsep}{4.5pt}
\begin{tabular}{l ccc}
\toprule
\textbf{Polygonizer}
& \textbf{Room F1}
& \textbf{Corner F1}
& \textbf{Angle F1} \\
\midrule
Douglas--Peucker (DP) & 98.19 & 90.81 & 81.56 \\
\textbf{Geometry-gated $^\dagger$}
& \topvalue{98.29} & \topvalue{91.29} & \topvalue{90.38} \\
\bottomrule
\end{tabular}
\normalsize
\caption{Polygonizer ablation on the Structured3D Validation Split. The vertex refiner ($R=2$) and $D_4$ averaging are enabled, and each variant uses its validation-selected contour parameters.}
\label{tab:ablation_polygonizer}
\end{table}

\paragraph{Vertex-Refinement Depth.}
Table~\ref{tab:ablation_depth} shows that one refinement step improves Room, Corner, and Angle F1 by $0.45$, $0.66$, and $0.66$ points, respectively. One and two refinement steps yield nearly identical performance, differing by only $0.03$ mean F1 points. As accuracy is essentially unchanged, we keep $R=2$ as a fixed default.

\begin{table}%
\centering
\small
\setlength{\tabcolsep}{4pt}
\begin{tabular}{l ccc}
\toprule
\textbf{Refinement Depth}
& \textbf{Room F1}
& \textbf{Corner F1}
& \textbf{Angle F1} \\
\midrule
$R=0$ (no vertex updates) & 97.85 & 90.65 & 89.78 \\
$R=1$ & \topvalue{98.29} & \topvalue{91.31} & \topvalue{90.44} \\
$\boldsymbol{R=2}^{\dagger}$
& \topvalue{98.29} & 91.29 & 90.38 \\
$R=3$ & 98.20 & 91.21 & 90.29 \\
$R=4$ & 98.20 & 91.22 & 90.35 \\
\bottomrule
\end{tabular}
\normalsize
\caption{Vertex-refinement depth on the Structured3D Validation Split. Geometry-gated polygonization and $D_4$ averaging are enabled.}
\label{tab:ablation_depth}
\end{table}

\begin{table}[!t]
\centering
\small
\setlength{\tabcolsep}{1.8pt}
\begin{tabular}{l ccc}
\toprule
\textbf{Configuration}
& \textbf{Room F1}
& \textbf{Corner F1}
& \textbf{Angle F1} \\
\midrule
Base geometry-gated extraction & 97.81 & 90.41 & 89.51 \\
\quad + vertex refiner ($R=2$) & 98.02 & 91.02 & 90.13 \\
\quad + $D_4$ field averaging
& \topvalue{98.29} & \topvalue{91.29} & \topvalue{90.38} \\
\bottomrule
\end{tabular}
\normalsize
\caption{Contributions of vertex refinement and $D_4$ averaging on the Structured3D validation split.}
\label{tab:ablation_stack}
\end{table}

\paragraph{Where Does the Accuracy Come From?}
Table~\ref{tab:ablation_stack} evaluates our central hypothesis. The fixed-scale SDF with deterministic geometry-gated extraction achieves a mean F1 of $92.58$. The vertex refiner adds $0.48$ points, and $D_4$ field averaging adds $0.26$ points, for a combined gain of $0.74$ points. With $D_4$ averaging, inverse-aligned fields share a pixel grid and can be averaged before room extraction and polygonization without matching rooms or vertices. Changing the SDF target from per-image normalization to fixed-scale truncation improves mean F1 by $7.88$ points (Table~\ref{tab:ablation_representation}). Thus, most of the reconstruction accuracy arises from the field representation and lightweight vectorization, while refinement and field averaging provide incremental corrections.
\section{Conclusions}

We showed that we can accurately reconstruct floorplans without large polygon decoders when the dense prediction target exposes the necessary geometry. Our fixed-scale truncated SDF provides room-support, boundary-distance, and interior-depth cues, enabling deterministic field-to-vector operations to recover most of the polygon structure. A $0.19$M-parameter refiner corrects only residual vertex-localization errors. The resulting $41.1$M-parameter system achieves competitive room and corner reconstruction, and the best Angle F1 on Structured3D. On the SceneCAD validation split, it matches the highest Room IoU while achieving the best Corner and Angle F1. These results highlight the combined effectiveness of fixed-scale SDF prediction and geometry-aware vectorization. Future work will investigate whether fixed-scale SDF supervision and field features can further improve structured polygon decoders, together with more robust field prediction under occlusion, improved room-instance separation, and efficient rotation-equivariant field aggregation.

\FloatBarrier

\clearpage
\appendix
\setcounter{secnumdepth}{2}
\setcounter{table}{0}
\setcounter{figure}{0}
\setcounter{equation}{0}
\renewcommand{\thetable}{S\arabic{table}}
\renewcommand{\thefigure}{S\arabic{figure}}
\renewcommand{\theequation}{S\arabic{equation}}
\twocolumn[{\centering\LARGE\bfseries Supplementary Material\par\bigskip}]

\section{Additional Implementation Details}
\label{appx:implementation_details}

\subsection{Architecture, Training, and Inference}
\label{appx:architecture_training}

\paragraph{Network Architecture.}
SDFNet pairs a ResNet-50 encoder pretrained on ImageNet~\cite{he2016deep_resnet} with a five-stage U-Net-style decoder~\cite{ronneberger2015u_unet}. We average the pretrained RGB filters in the first convolution across channels to initialize the single-channel input layer. The encoder stages contain $256$, $512$, $1024$, and $2048$ channels, and the decoder produces feature maps with $512$, $256$, $128$, $64$, and $32$ channels. A $1\times1$ prediction layer followed by $\tanh$ maps the full-resolution $32$-channel feature map to one truncated signed distance field (SDF). SDFNet has $40{,}903{,}393$ parameters.

The vertex refiner samples the full-resolution $32$-channel decoder map $\mathbf{d}_0$ and the $64$-channel map $\mathbf{d}_1$, which is bilinearly upsampled to the input resolution. We concatenate these features with the SDF value, the two first-order spatial derivatives, the absolute Laplacian, and seven geometric features, yielding the $107$-dimensional descriptor in Eq.~\eqref{eq:vertex_descriptor} of the main paper. The geometric features comprise the two incident unit-edge directions, the two edge lengths divided by $50$, and the interior angle divided by $\pi$. We embed the descriptor into $128$ channels, process it with three residual circular message-passing layers, and map the results to a two-dimensional offset. The refiner has $187{,}842$ parameters, for a total of $41{,}091{,}235$ parameters for the complete learned system.

\paragraph{Optimization.}
Table~\ref{tab:supp_training_settings} lists the training settings. We use AdamW~\cite{loshchilov2019decoupled}, clipping the SDFNet gradient norm to $10$. We maintain an exponential moving average (EMA) during SDFNet training. Let $\boldsymbol{\phi}$ denote the current SDFNet parameters and $\boldsymbol{\phi}_{\mathrm{EMA}}$ their moving-average copy, initialized from $\boldsymbol{\phi}$. After each optimization step, we update the moving average as follows
\begin{equation}
\boldsymbol{\phi}_{\mathrm{EMA}}
\leftarrow
0.999\,\boldsymbol{\phi}_{\mathrm{EMA}}
+0.001\,\boldsymbol{\phi}.
\end{equation}
We save EMA weights and select checkpoints and hyperparameters on validation. We use SDFNet epoch $190$ for Structured3D and epoch $110$ for SceneCAD. The Structured3D refiner was selected at epoch $5$.

\begin{table*}[t]
\centering
\renewcommand{\arraystretch}{1.08}
\begin{tabular*}{\linewidth}{@{\extracolsep{\fill}}lcc@{}}
\toprule
\textbf{Setting} & \textbf{Structured3D} & \textbf{SceneCAD} \\
\midrule
Input resolution & $256\times256$ & $256\times256$ \\
SDF truncation $\tau$ & $32$ px & $32$ px \\
Loss weights $(\lambda_g,\beta,\sigma)$ & $(0.2,5,3\ \mathrm{px})$ & $(0.2,5,3\ \mathrm{px})$ \\
SDF batch size & $8$ & $8$ \\
SDF optimizer $(\mathrm{lr},\mathrm{wd})$ & AdamW $(3\!\times\!10^{-4},10^{-4})$ & AdamW $(3\!\times\!10^{-4},10^{-4})$ \\
SDF training epochs & $200$ & $110$ \\
SDF learning-rate schedule & $300$-epoch cosine to $10^{-6}$ & $10\times$ LR drop at epoch $100$ \\
EMA decay / selected SDF epoch & $0.999$ / $190$ & $0.999$ / $110$ \\
\midrule
Refiner batch size / epochs & $8$ / $40$ & $8$ / $20$ \\
Refiner optimizer $(\mathrm{lr},\mathrm{wd})$ & AdamW $(10^{-4},10^{-4})$ & AdamW $(10^{-4},10^{-4})$ \\
Refiner schedule & cosine to $10^{-6}$ & cosine to $10^{-6}$ \\
Training / inference iterations & $3$ / $2$ & $3$ / $2$ \\
Maximum coordinate offset $m$ & $15$ px & $15$ px \\
Corner-assignment radius $\rho$ & $25$ px & $15$ px \\
Unassigned-boundary weight & $0.5$ & $0.5$ \\
Inference-time field averaging & $D_4$ (eight predictions) & disabled \\
\bottomrule
\end{tabular*}
\normalsize
\caption{Training and Inference Settings. The refiner architecture
and objectives are shared. The corner-assignment radius is selected on each
validation split to reflect the corresponding annotation tolerance.}
\label{tab:supp_training_settings}
\end{table*}
\paragraph{Occupancy Baseline.}
The occupancy baseline uses a sigmoid head, is trained with equally weighted binary cross entropy and soft Dice losses, and applies a fixed, untuned threshold of $0.5$ before the Euclidean distance transform (EDT).

\paragraph{Data Augmentation.}
We transform the density map and SDF target together. We sample horizontal and vertical flips independently with probability $0.5$, followed by a rotation sampled uniformly from $\{0^\circ,90^\circ,180^\circ,270^\circ\}$. We then independently apply three input-only perturbations with probability $0.5$ each. We sample a brightness offset from $\mathcal{U}(-0.15,0.15)$, contrast scaling from $\mathcal{U}(0.7,1.3)$ about the image mean, and Gaussian noise with standard deviation sampled from $\mathcal{U}(0.01,0.05)$. We clip the result to the $[0,1]$ range.

\paragraph{$\boldsymbol{D_4}$ Field Averaging.}
On Structured3D, we average eight aligned fields from rotations and reflections~\cite{lim2017enhanced}. Given density map $\densitymap$, the inverse-aligned predictions of $\predictornetwork$ yield
\begin{equation}
\label{eq:supp_d4}
\bar{\mathbf{S}}
=
\frac{1}{8}\sum_{g\in D_4}
 g^{-1}\!\left(\predictornetwork(g(\densitymap))\right).
\end{equation}
We use $\bar{\mathbf{S}}$ for region extraction and the refiner’s SDF features. Decoder maps $\mathbf{d}_0$ and $\mathbf{d}_1$ come from the untransformed forward pass.
\subsection{Computational Cost}
\label{appx:computational_cost}

Table~\ref{tab:supp_inference_cost} reports inference costs on one NVIDIA H200 with FP32, batch size $1$, $256\times256$ inputs, and one CPU thread. After $20$ warm-up calls, we evaluate all $241$ Structured3D test scenes three times. Timing covers preloaded normalized CPU inputs through final CPU
polygons, including transfers, geometric processing, and refinement. It excludes disk I/O, model loading, and evaluation. Memory denotes peak allocated GPU tensor memory.

\begin{table}[ht]
\centering
\small
\begin{tabular*}{\linewidth}{@{\extracolsep{\fill}}lrr@{}}
\toprule
\textbf{Method} & \textbf{Latency (ms)} & \textbf{Memory (GiB)} \\
\midrule
HEAT & 73.19 & 0.407 \\
RoomFormer & 15.61 & 0.243 \\
PolyRoom & 56.57 & 1.207 \\
FRI-Net & 306.09 & 5.586 \\
CAGE & 25.70 & 0.911 \\
Ours, without $D_4$ & 28.87 & 0.222 \\
Ours, with $D_4$ & 79.49 & 0.223 \\
\bottomrule
\end{tabular*}
\normalsize
\caption{Inference Cost. Mean latency and peak
allocated GPU memory on Structured3D.}
\label{tab:supp_inference_cost}
\end{table}

\begin{table}[t]
\centering
\small
\begin{tabular*}{\linewidth}{@{\extracolsep{\fill}}lr@{}}
\toprule
\textbf{Method} & \textbf{Estimated hours} \\
\midrule
HEAT & 3.70 \\
RoomFormer & 4.84 \\
PolyRoom & 24.67 \\
FRI-Net & 15.85 \\
CAGE & 17.17 \\
Ours & 0.79 \\
\bottomrule
\end{tabular*}
\normalsize
\caption{Estimated Training Cost. H200 estimates exclude validation, checkpoint saving, startup, and configuration search.}
\label{tab:supp_training_cost}
\end{table}

Training estimates in Table~\ref{tab:supp_training_cost} cover $393$, $500$, and $560$ epochs for HEAT, RoomFormer, and CAGE, respectively. PolyRoom includes $222$ Mask2Former epochs and $360$ polygon-prediction epochs. \par FRI-Net includes $435$ encoder pretraining epochs and three stages of $600$ epochs each. The FloorSDF estimate covers $190$ SDFNet epochs, proposal generation, and $5$ refiner epochs.

FloorSDF achieves the lowest estimated training cost and peak allocated GPU memory among benchmarked methods. Without $D_4$ averaging, its inference latency is comparable to CAGE.
\subsection{Dataset Processing and Evaluation Protocol}
\label{appx:data_protocol}

\begin{table*}[t]
\centering
\renewcommand{\arraystretch}{1.08}
\begin{tabular*}{\linewidth}{@{\extracolsep{\fill}}lcc@{}}
\toprule
\textbf{Setting} & \textbf{Structured3D} & \textbf{SceneCAD} \\
\midrule
Region extraction
& watershed, $\alpha{=}0.09$, $\delta{=}0.05$
& largest $8$-connected component \\
Valid region area
& $[131,0.70HW]$ px & $[200,HW]$ px \\
Douglas--Peucker tolerance $\epsilon$
& $1.6$ px & $10$ px \\
Minimum rectified-edge length
& $6$ px & $7$ px \\
Multi-region gate $(\vartheta,\eta_s,\eta_R)$
& $(20^\circ,0.90,0.00)$ & -- \\
Single-region gate $(\vartheta,\eta_s,\eta_a,\eta_R)$
& $(5^\circ,0.80,1^\circ,0.96)$
& $(5^\circ,0.80,1^\circ,0.96)$ \\
Initial image-axis snap tolerance
& $19.5^\circ$ & $10^\circ$ \\
Post-refinement gate $(\vartheta,\eta_s,\eta_a,\eta_R)$
& $(20^\circ,0.85,5^\circ,0.88)$
& $(10^\circ,0.85,5^\circ,0.97)$ \\
Consecutive-vertex merge distance
& $1.5$ px & $3$ px \\
\bottomrule
\end{tabular*}
\normalsize
\caption{Field-to-polygon Configurations. Values were selected on
the corresponding validation protocol. ``--'' denotes an inactive setting.}
\label{tab:supp_geometry_settings}
\end{table*}

\paragraph{Structured3D.}
We follow the preprocessing protocol of RoomFormer~\cite{P04_yue2023roomformer} and the nominal official Structured3D split~\cite{zheng2020structured3d} of $3{,}000$ training, $250$ validation, and $250$ test scenes. Public annotation filtering leaves $2{,}964$,
$247$, and $241$ valid scenes, respectively. We evaluate the same $241$ scenes as MonteFloor~\cite{stekovic2021montefloor} and RoomFormer. The preprocessing metadata excludes test scenes $3261$, $3271$, $3276$, $3296$, $3342$, $3387$, $3398$, $3466$, and $3496$.

\paragraph{SceneCAD.}
The processed SceneCAD split~\cite{avetisyan2020scenecad,P04_yue2023roomformer} contains $828$ training samples and $127$ validation samples. Each sample has one annotated room polygon. No separate public test split is available. Following prior SceneCAD comparisons, we use the same validation split for both configuration selection and reported evaluation. The extraction mode is fixed at the benchmark level. The method never receives a sample-specific ground-truth room count.

\newpage
For both datasets, the input is a normalized $256\times256$ top-down point density map. We exclude doors and windows, round room vertices to pixel coordinates, and fill each room separately. For each room, exact Euclidean distance transforms of its foreground and background masks produce the signed pixel distances. We combine the room fields by pointwise minimum before applying fixed-scale truncation. Structured3D evaluation follows the public protocol with room-IoU, corner, and angle thresholds of $0.5$, $10$ pixels, and $5^\circ$, respectively. SceneCAD reports mean Room IoU and uses $20$ pixels and $5^\circ$ for corner and angle matching.

\subsection{Geometry-Gated Polygonization}
\label{appx:geometry_polygonization}
\paragraph{Region Extraction.}
Table~\ref{tab:supp_geometry_settings} lists the settings for each dataset. For Structured3D, we clean the sign mask with a $3\times3$ closing and opening morphological operation. Connected components of pixels deeper than $\max(0.09\lVert\mathbf{D}\rVert_\infty,0.05)$ form watershed markers. OpenCV marker-based watershed propagates them inside the cleaned room support, after which we remove regions outside the area range $[131,0.70HW]$.
\newpage
For SceneCAD, we split the sign mask into $8$-connected components, and retain the largest component with at least $200$ pixels.

\paragraph{Orthogonal-frame Evidence.}
For every recovered region, we trace the largest external contour and obtain an orientation-neutral polygon using Douglas--Peucker simplification. Let $\omega_j$ and $\ell_j$ be the direction and length of its $j$-th edge. To determine whether rectification is supported by the polygon geometry, we estimate a dominant orthogonal frame $\theta_f$ from these edge directions and compute its support $s$, defined as the fraction of total edge length aligned with the frame within an angular tolerance.
\newpage
\begin{equation}
\label{eq:supp_frame}
\begin{aligned}
\theta_f
&=\frac{1}{4}\arg\!\left(\sum_j \ell_j e^{4\mathrm{i}\omega_j}\right),\\
s
&=\frac{\sum_j \ell_j\,
\mathbf{1}[d_{\perp}(\omega_j,\theta_f)\leq\vartheta]}
{\sum_j\ell_j}.
\end{aligned}
\end{equation}

where $d_{\perp}$ is the smallest angular distance to either axis of the frame and $\vartheta$ is the support tolerance. The fourth angular moment makes the estimate invariant to $90^\circ$ changes in edge direction. When at least two regions are recovered, a shared frame is estimated from all valid contours; otherwise, the frame is estimated from the single region.

When the support gate passes, it rotates the vertices into the estimated frame. Then, we collapse edges with the same dominant direction, assign a common coordinate to horizontal and vertical edge endpoints, and remove short edges, for at most $50$ iterations. The resulting rectified polygon is rotated back to the image coordinate system and accepted only if it satisfies the support and raster-IoU conditions described in Stage~II of the main paper. For a single region, the initial candidate must additionally have a frame within $1^\circ$ of the image axes. This conservative gate preserves SceneCAD boundaries that are genuinely oblique. After vertex refinement, the frame is re-estimated, and a second self-consistency gate may remove small residual deviations. This cleanup does not add rooms, vertices, or edges.

\newpage
\subsection{Vertex-Refiner Supervision}
\label{appx:refiner_supervision}

SDFNet remains frozen while we train the refiner on proposals generated by Stage~II. We greedily pair predicted rooms with unused ground-truth rooms by raster IoU and discard pairs with IoU at most $0.3$. Within each retained pair we use the Hungarian algorithm to match the predicted vertices one-to-one to ground-truth corners by Euclidean distance. Matches farther than $\rho$ are rejected.

Let $\mathcal{A}_r$ be the accepted corner matches at step $r$, $\mathbf{c}_{\pi_r(i)}$ the corner assigned to vertex $\mathbf{v}_i^{(r)}$, and $\mathbf{q}_i^{(r)}$ its nearest point on the ground-truth boundary. We also define $b_i^{(r)}=\lVert\mathbf{q}_i^{(r)}-\mathbf{v}_i^{(r)}\rVert_2$. With $\operatorname{clip}_m$ denoting coordinate-wise clipping to
$[-m,m]$, we define
\begin{equation}
\begin{aligned}
\mathbf{u}_{i,c}^{(r)}&=\operatorname{clip}_m(\mathbf{c}_{\pi_r(i)}-\mathbf{v}_i^{(r)}),\\
\mathbf{u}_{i,b}^{(r)}&=\operatorname{clip}_m(\mathbf{q}_i^{(r)}-\mathbf{v}_i^{(r)}).
\end{aligned}
\end{equation}
The target and weight are then
\begin{equation}
\label{eq:supp_refiner_target}
(\mathbf{t}_i^{(r)},a_i^{(r)})
=
\begin{cases}
(\mathbf{u}_{i,c}^{(r)},1), & i\in\mathcal{A}_r,\\
(\mathbf{u}_{i,b}^{(r)},0.5),
& i\notin\mathcal{A}_r,\ b_i^{(r)}\leq2m,\\
(\mathbf{0},0), & \text{otherwise}.
\end{cases}
\end{equation}

Thus, vertices with unambiguous corner correspondence learn corner localization, while extra contour vertices are softly projected toward a valid wall boundary. Both datasets use this supervision, with only $\rho$ being different as reported in Table~\ref{tab:supp_training_settings}. We normalize the weighted coordinate-wise $L_1$ loss by the fixed $2N$ coordinates of a polygon and average over valid polygon-step pairs. We recompute targets and descriptors after each of three updates. Detaching coordinates between steps prevents backpropagation through earlier updates.

\clearpage
\section{Additional Ablation Results}
\label{appx:additional_ablations}

\subsection{Backbone Capacity}

We compare ResNet-18, ResNet-50, and ResNet-101 using the per-room SDF target, fixed geometry settings, $D_4$ averaging, and the same $0.19$M-parameter refiner architecture. Each predictor is trained for $200$ epochs and receives a separately trained refiner with a $40$-epoch budget. Checkpoints are selected on validation. We initialize ResNet-18 with ImageNet V1 weights and ResNet-50/101 with ImageNet V2 weights.

\begin{table}[ht]
\centering
\small
\begin{tabular*}{\linewidth}{@{\extracolsep{\fill}}lrrrr@{}}
\toprule
\textbf{Backbone} & \textbf{Params (M)} & \textbf{Room} & \textbf{Corner} & \textbf{Angle} \\
\midrule
ResNet-18  & 20.97 & 98.01 & 89.61 & 88.83 \\
ResNet-50  & 41.09 & 98.59 & 91.00 & 90.23 \\
ResNet-101 & 60.08 & 98.74 & 91.91 & 91.10 \\
\bottomrule
\end{tabular*}
\normalsize
\caption{Backbone capacity. We report Room, Corner, and Angle F1 on all $241$ Structured3D test
scenes with $D_4$ and refinement. Parameter counts
include the refiner.}
\label{tab:supp_backbone_capacity}
\end{table}

Table~\ref{tab:supp_backbone_capacity} shows that increasing backbone capacity improves geometric accuracy, while ResNet-18 provides a smaller-model option.

\subsection{Representation and Geometry}

We compare the updated truncated SDF (TSDF) predictor with the occupancy baseline using identical Douglas--Peucker extraction, a shared pixel-distance scale, and no rectification, refinement, or $D_4$. A shared simplification tolerance of $5$ pixels was selected on validation.

\newpage
Table~\ref{tab:supp_plain_dp} shows that TSDF improves Corner/Angle F1 by $10.5/8.6$ points without
rectification. Together with the geometry ablation in Table~\ref{tab:ablation_polygonizer} of the main paper, these results support complementary contributions from distance prediction and explicit geometric reconstruction.

\begin{table}[ht]
\centering
\small
\begin{tabular*}{\linewidth}{@{\extracolsep{\fill}}lrrr@{}}
\toprule
\textbf{Representation} & \textbf{Room} & \textbf{Corner} & \textbf{Angle} \\
\midrule
Occupancy+EDT & 92.19 & 79.04 & 68.90 \\
Updated TSDF & 97.76 & 89.51 & 77.46 \\
\bottomrule
\end{tabular*}
\normalsize
\caption{Representation Comparison without
Rectification. Structured3D test F1 with matched
Douglas--Peucker extraction and refinement/$D_4$
disabled.}
\label{tab:supp_plain_dp}
\end{table}
\section{Limitations}
\label{appx:limitations}
Preserving connectivity cannot prevent intersections or ensure consistent shared walls. Errors in the SDF sign or interior structure propagate to region extraction, and the fixed-connectivity refiner cannot add or remove rooms, edges, or vertices. The orthogonal-frame gate handles arbitrary contours and can preserve oblique walls, but a layout containing several incompatible dominant frames may not benefit from shared rectification. Its thresholds and pixel-scale distances are selected at the fixed $256\times256$ resolution and would require scaling or revalidation at a substantially different resolution.

Structured3D uses eight SDF forward passes for $D_4$ averaging, increasing inference computation despite the compact learned model. With the SceneCAD extractor, $D_4$ averaging, and no refiner, the frozen Structured3D predictor achieved $84.9$ Room IoU and $77.0/59.0$ Corner/Angle F1 on SceneCAD validation. SceneCAD has no public test split. We use validation for both selection and evaluation. Future work will evaluate the accuracy and cost of larger refiners, topology-changing updates, rotation-equivariant field prediction, and transfer to other datasets.

\onecolumn
\section{Additional Qualitative Results}
\label{appx:qualitative_results}

\subsection{Structured3D}
\label{appx:structured3d_results}
Figure~\ref{fig:more_qualitative_results_on_structure3d} compares reconstructions on six Structured3D test scenes with different room sizes, shapes, and layouts.
\begin{center}
\includegraphics[width=\linewidth,height=523pt,keepaspectratio]{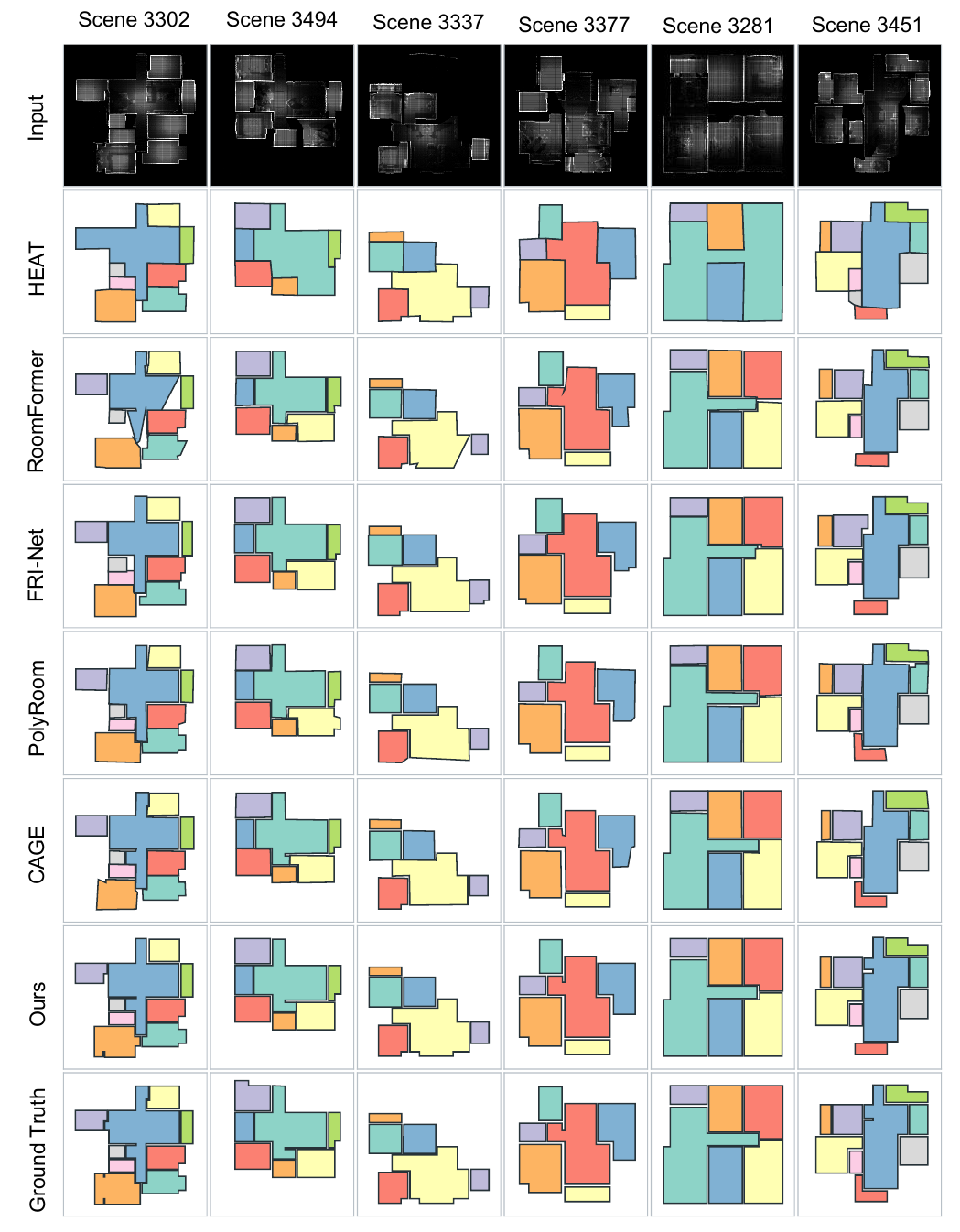}
\captionof{figure}{Additional Structured3D Comparisons. Columns denote test scenes. Rows show the input, predictions from HEAT, RoomFormer, FRI-Net, PolyRoom, CAGE, and our method, followed by the ground truth. Room colors are matched to ground-truth instances by raster IoU for visualization. In these examples, our reconstruction most closely preserves shared boundaries, orthogonal partitions, and small-room geometry.}
    \label{fig:more_qualitative_results_on_structure3d}
\end{center}

\clearpage
\subsection{SceneCAD}
\label{appx:scenecad_results}

Figure~\ref{fig:qualitative_comparison_on_sceneCAD} includes rooms with oblique edges and irregular outlines. Our method retains the orientation-neutral candidate when the orthogonal-frame evidence or shape-consistency test is insufficient, so the shared vectorizer does not force every room into image-axis-aligned geometry.

\begin{center}
\includegraphics[width=\linewidth,height=440pt,keepaspectratio]{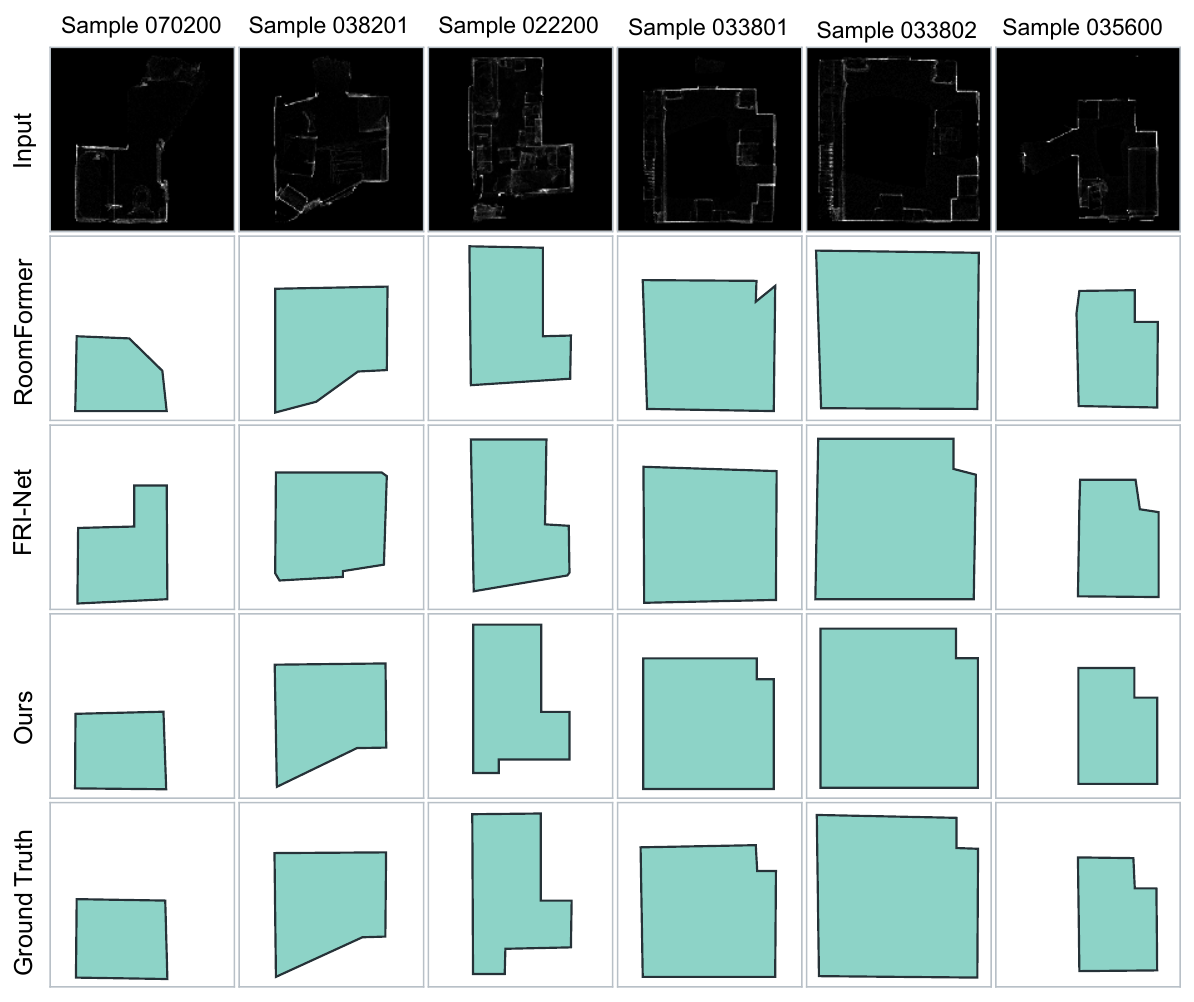}
\captionof{figure}{Qualitative Comparison on SceneCAD. Columns show validation samples. Rows show the input density map, predictions from RoomFormer and FRI-Net, our reconstruction, and the ground truth. These examples illustrate cases with sparse observations, oblique walls, and irregular corners, where our method more closely preserves the room boundary and corner geometry. We include only RoomFormer and FRI-Net because SceneCAD-trained checkpoints could be obtained only for these baselines.}
   \label{fig:qualitative_comparison_on_sceneCAD}
\end{center}

\clearpage
\section{Failure Cases}
\label{appx:failure_cases}

We examine how missing or ambiguous scan evidence affects room separation on Structured3D and corner localization on SceneCAD.

\subsection{Structured3D}
\label{appx:failure_structured3d}
The principal Structured3D failure mode is an error in room support or instance separation. Weak or missing wall evidence can remove a ridge in the predicted field, causing adjacent rooms to merge before polygonization. Conversely, a noisy interior can produce an incorrect seed and room split. Because Stage~III preserves the initial connectivity, it can improve existing vertices but cannot recover a missing room boundary or create a new polygon.
Figure~\ref{fig:failure_cases_structured_3d} shows these cases.

\begin{center}
\includegraphics[width=\linewidth,height=450pt,keepaspectratio]{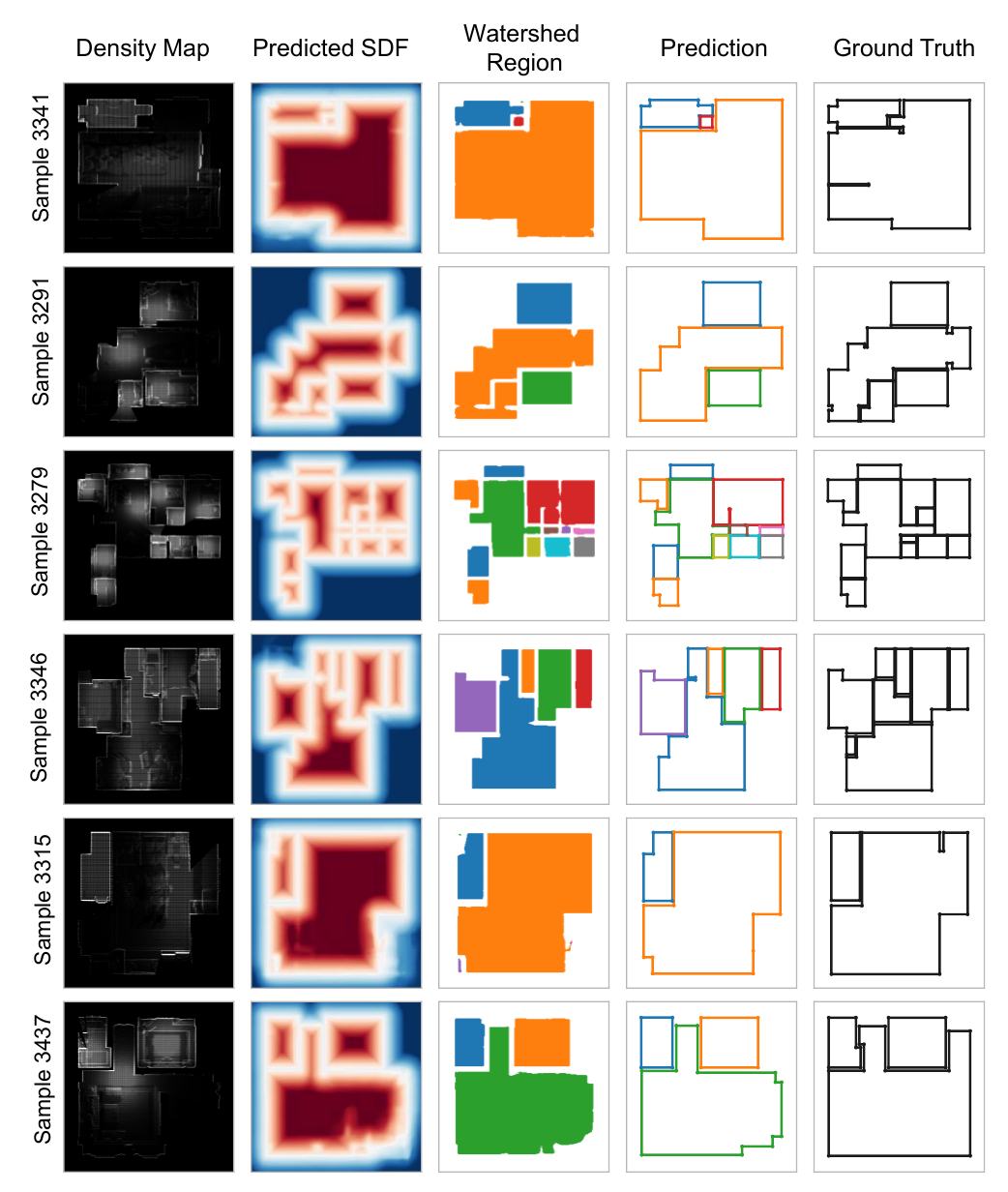}
\captionof{figure}{Structured3D Failure Cases. Each row shows the input density map, predicted SDF, watershed regions, final reconstruction, and ground truth. Weak or missing SDF ridges can merge adjacent rooms, while noisy interior structure can produce incorrect splits. Because refinement preserves the recovered topology, it cannot restore missing rooms or wall boundaries.}
   \label{fig:failure_cases_structured_3d}
\end{center}

\clearpage
\subsection{SceneCAD}
\label{appx:failure_scenecad}
SceneCAD errors commonly arise when sparse scan evidence rounds a corner or removes a shallow notch from the zero-level region. Contour simplification can then omit a required vertex, while an inaccurate local field may move an existing vertex toward the wrong boundary. The geometry gate generally preserves oblique walls, but it cannot restore detail that is absent from the predicted mask. Representative examples appear in Figure~\ref{fig:failure_cases_scenecad}.

\begin{center}
\includegraphics[width=\linewidth,height=535pt,keepaspectratio]{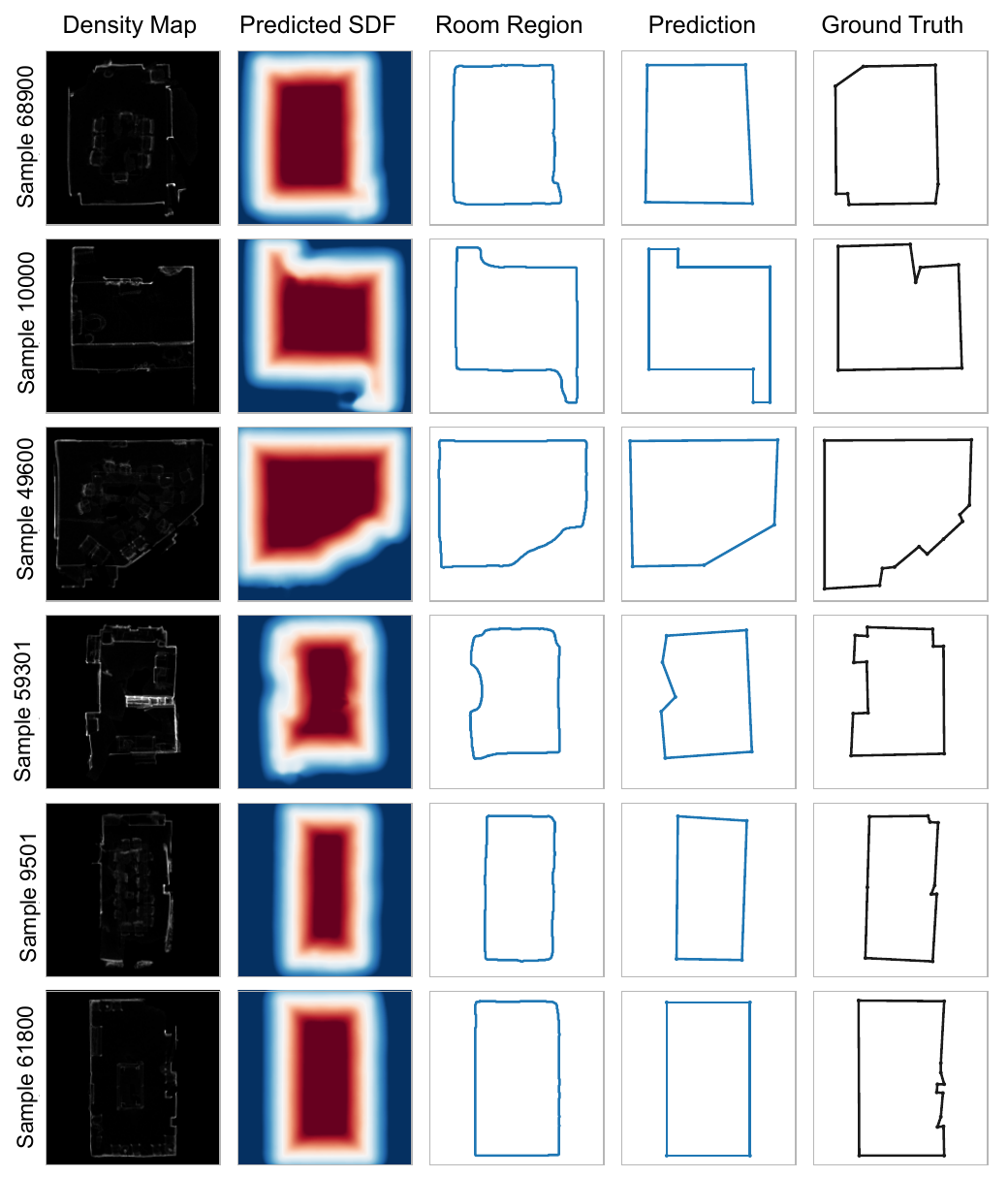}
\captionof{figure}{SceneCAD Failure Cases. Each row shows the input density map, predicted SDF, room region through retained zero-level contour, final polygon, and ground truth. Incomplete or rounded field boundaries can remove shallow notches and short oblique segments. The fixed-connectivity refiner can reposition existing vertices but cannot recover omitted corners.}
   \label{fig:failure_cases_scenecad}
\end{center}
\end{document}